%% file: acl_latex.tex
\documentclass[11pt]{article}

\usepackage[preprint]{acl}

\usepackage{times}
\usepackage{latexsym}
\usepackage[T1]{fontenc}

\usepackage[utf8]{inputenc}
\usepackage{microtype}

\usepackage{inconsolata}

\usepackage{graphicx}
\usepackage{booktabs}
\usepackage{amsmath}
\usepackage{listings}

\title{Does Reasoning Improve Multilingual Factual Accuracy in LLMs?\\
Evidence from Indic Languages}
\author{Raviraj Joshi \\ NVIDIA \\ \texttt{ravirajj@nvidia.com}}

\begin{document}
\maketitle
\begin{abstract}
Large language models (LLMs) are often less accurate on factual questions outside English. We examine whether inference-time reasoning narrows this gap using IndicQuest-v2, a parallel benchmark of 3,471 questions in English and 19 Indic languages. We evaluate 18 models and checkpoints spanning open-weight and closed-source systems. Among closed-source models, Gemini 3.8 Flash achieves the highest Indic accuracy (85.0\%), followed by GPT-6 Luna (77.7\%); among open-weight models, Kimi K3 leads at maximum reasoning effort (78.5\%), followed by NemoChonk Flash (75.9\%). We rank languages by non-reasoning accuracy and identify three relative score tiers. In within-model comparisons, reasoning increases mean Indic accuracy by 16.0 percentage points, versus 6.8 points in English, and reduces the mean English--Indic gap from 18.7 to 9.5 points. Gains are largest in the lowest-scoring language tier. Despite the India-focused questions, English outperforms the Indic-language mean in every evaluated model setting. Reasoning narrows the mean gap, but Indic accuracy with reasoning (53.6\%) remains below English accuracy without reasoning (56.3\%). These results suggest that reasoning can improve multilingual factual accuracy disproportionately, while potentially creating an inference-compute tax for achieving comparable accuracy outside English.
\end{abstract}

\begin{figure}[!ht]
\centering
\includegraphics[width=\columnwidth]{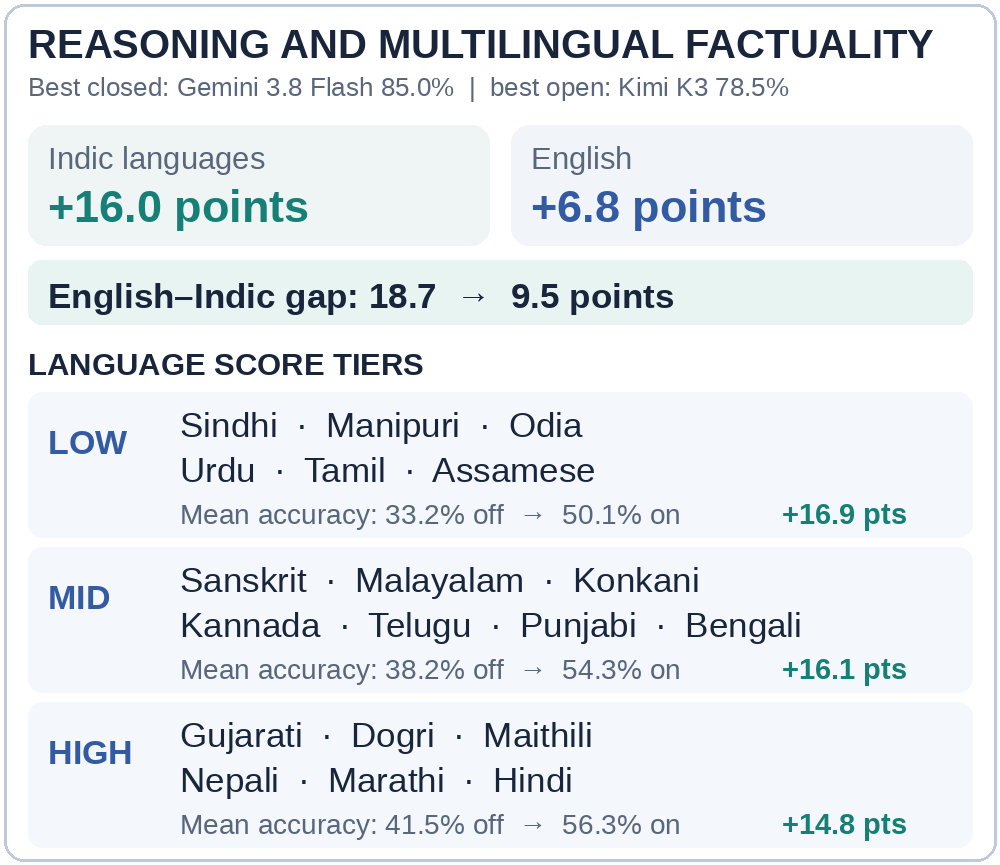}
\caption{Study overview. Gains compare reasoning and non-reasoning settings for the same 14 models. Tiers order Indic languages by non-reasoning accuracy and show mean accuracy in each mode.}
\label{fig:overview}
\end{figure}

\section{Introduction}
Large language models (LLMs) are frequently assessed in English even when they are used across languages. In factual question answering, an English score alone cannot show whether the same fact is accessible when the question is phrased in another language. Many non-English languages receive less pretraining exposure and incur less efficient tokenization, factors that may contribute to lower factual accuracy than in English \citep{liu2025tracing,lundin2026tokentax}. Parallel questions keep the target fact fixed and make this disparity measurable. A further question is whether enabling inference-time reasoning reduces it.

We study this question with IndicQuest-v2, which presents 3,471 factual questions in English and 19 Indic languages \citep{jain2026indicquest}. We evaluate 18 models spanning open-weight and closed-source systems, and compare reasoning and non-reasoning settings within models for which both are available. The study contributes a model ranking on Indic factuality, a score-based ranking of the 19 languages, and a paired analysis of reasoning gains relative to English (Figure~\ref{fig:overview}). Because answers must also be in the question's language, we assess how this requirement affects the measured gap through a language- and script-agnostic re-judging analysis. The aggregate Indic reasoning gain changes only from 16.0 to 16.2 points under this alternate scoring. The Indic setting provides a case study of a broader multilingual issue: additional inference-time computation may be needed to recover accuracy outside English.

\section{Related Work}
\paragraph{Multilingual factuality.} X-FACTR probes cross-lingual factual retrieval \citep{jiang2020xfactr}, while MKQA and MultiQ study open-ended question answering across many languages \citep{longpre2021mkqa,holtermann2024multiq}. IndicQuest introduced India-specific factual questions across 20 languages \citep{rohera2024indicquest}; MILU evaluates multiple-choice knowledge in 11 Indic languages \citep{verma2025milu}, and Indic-QA studies context-grounded answers in 11 \citep{singh2025indicqa}. Factual recall can vary with the language of inquiry, including for culturally specific facts \citep{aggarwal2025language,tanwar2025nation,rohera2025better}. We use the larger IndicQuest-v2 collection \citep{jain2026indicquest} to compare model and language rankings on parallel short-answer questions.

\paragraph{Reasoning across languages.} Chain-of-thought (CoT) prompting elicits intermediate steps through demonstrations or a zero-shot instruction \citep{wei2022cot,kojima2022zeroshot}. Multilingual CoT studies show that reasoning accuracy and trace behavior vary across languages \citep{shi2023multilingual,lai2024mcot,zhao2026cot}. Chain-of-Translation Prompting (CoTR) instead translates a lower-resource-language input into English before performing the task; it has been studied on Marathi classification and generation tasks \citep{kowtal2024cotr}. GeoFact-X evaluates language-consistent factual reasoning traces in five languages \citep{hwang2025geofact}. Yet CoT prompts do not consistently improve multilingual claim verification \citep{singhal2024factchecking}, and test-time scaling has produced smaller non-English gains in mathematics \citep{son2025linguistic}. On AfriMMLU, reasoning models outperform non-reasoning peers across African languages \citep{lundin2026tokentax}. Macaron finds strong multilingual accuracy for reasoning-mode models on culturally grounded reasoning tasks \citep{elsetohy2026macaron}; separate factual QA work shows that thinking can also overturn correct direct answers \citep{wang2026margo}. We examine within-model reasoning-mode differences on parallel factual questions without prompting translation or training a new reasoning model.

\section{Evaluation}
\paragraph{Benchmark and scoring.} IndicQuest-v2 contains the same 3,471 question identifiers in English and each of 19 Indic languages, yielding 69,420 question--language instances. Models are asked for a one-to-five-word answer in the question's language and may return null when uncertain. A Gemma 4 31B judge assesses semantic equivalence to the language-specific reference; an answer in another language is marked incorrect. Accuracy is the percentage of questions judged correct. Refusals and responses without a valid answer or judgment count as incorrect. The exact generation and judge prompts are given in Appendices~\ref{sec:query} and~\ref{sec:judge}; dataset and model links are in Appendix~\ref{sec:hfresources}.

\paragraph{Models and comparisons.} We evaluate 18 models and checkpoints under 39 inference settings, including open-weight and closed-source systems. For Sarvam 105B, we report two public checkpoints. Nemotron 3.5 Super VL uses the public BF16 checkpoint with text-only inputs. Fourteen models have both reasoning-enabled and non-reasoning results across all 20 languages. We hold the benchmark questions and prompt fixed within each comparison. Qwen4 and Sarvam-105B-1711 use different sampling settings in their two modes, following their model recipes; the other twelve paired comparisons use the same listed sampling settings. The Muse Glimmer and NemoChonk model cards list reasoning-effort settings but no non-reasoning mode; we therefore compare effort levels separately from the on/off analysis \citep{meta2026glimmercard,mistral2026nemochonk,mistral2026nemochonknano}. Model identifiers and revisions are provided in supplementary metadata.

For models evaluated at multiple reasoning-effort levels, Table~\ref{tab:paired} shows the highest evaluated level used in the paired analysis; Appendix Table~\ref{tab:all} lists all evaluated levels. For each paired model, we first average accuracy equally across the 19 Indic languages, then average model-level differences equally across the 14 models. English gains use the same models. We define the English--Indic gap as English accuracy minus the 19-language mean and report its change between modes. To characterize language variation, we rank languages by their non-reasoning mean across these 14 models and divide the ranking into low (six), mid (seven), and high (six) score tiers. The labels denote relative benchmark performance, not language-resource status.

\begin{table*}[t]
\centering
\scriptsize
\begin{tabular}{lrrrrrrr}
\toprule
Model & Reasoning mode & Off & On & $\Delta$ Indic & $\Delta$ English & Gap closed & $\Delta$ refused \\
\midrule
Gemini 3.8 Flash~\citep{google2026gemini38} & Medium & -- & \textbf{85.0} & -- & -- & -- & -- \\
\cmidrule(lr){1-8}
GPT-6 Luna~\citep{openai2026luna} & Medium & 67.4 & 77.7 & +10.2 & +8.4 & +1.8 & -1.0 \\
\cmidrule(lr){1-8}
Sonnet 5.5~\citep{anthropic2026sonnet55} & Medium & \textbf{70.2} & 77.1 & +7.0 & +4.6 & +2.4 & -3.7 \\
\midrule
Gemma 4 26B A4B~\citep{gemmateam2026gemma4} & On & 34.2 & 56.4 & +22.2 & +6.3 & +15.9 & +3.4 \\
Gemma 4 31B~\citep{gemmateam2026gemma4} & On & 45.3 & 61.0 & +15.6 & +5.4 & +10.3 & +3.3 \\
\cmidrule(lr){1-8}
Gnani Evon 30B~\citep{gnani2026evon} & On & 23.2 & 42.2 & +19.0 & +14.2 & +4.8 & -0.6 \\
\cmidrule(lr){1-8}
Kimi K3~\citep{moonshot2026kimiPaper} & Maximum & \textbf{61.9} & \textbf{78.5} & +16.5 & +7.3 & +9.2 & +0.4 \\
\cmidrule(lr){1-8}
Muse Glimmer 30B~\citep{meta2026glimmer} & High & -- & 60.1 & -- & -- & -- & -- \\
\cmidrule(lr){1-8}
NemoChonk Flash~\citep{mistral2026mistral5} & Maximum & -- & 75.9 & -- & -- & -- & -- \\
NemoChonk Nano~\citep{mistral2026mistral5} & Maximum & -- & 60.1 & -- & -- & -- & -- \\
\cmidrule(lr){1-8}
Nemotron 3 Super 120B~\citep{nvidia2026nemotron3} & On & 26.1 & 54.2 & +28.1 & +6.7 & +21.4 & +5.2 \\
Nemotron 3.5 Lightning 30B~\citep{nvidia2026nemotron35} & On & 6.8 & 27.4 & +20.6 & +11.5 & +9.2 & +46.8 \\
Nemotron 3.5 Super VL 120B~\citep{nvidia2026nemotron35} & On & 38.4 & 62.8 & +24.3 & +7.8 & +16.5 & +15.3 \\
\cmidrule(lr){1-8}
Qwen3 30B A3B~\citep{qwen2025qwen3} & On & 12.4 & 32.7 & +20.3 & +8.8 & +11.5 & +1.5 \\
Qwen4 35B A3B~\citep{qwen2026qwen4} & On & 26.4 & 46.9 & +20.5 & +9.0 & +11.4 & +23.9 \\
\cmidrule(lr){1-8}
Sarvam 105B~\citep{sarvam2026models} & On & 43.2 & 44.9 & +1.6 & -2.8 & +4.4 & -0.2 \\
Sarvam 105B 1711~\citep{sarvam2026checkpoint} & On & 35.8 & 52.9 & +17.0 & +9.0 & +8.0 & +22.3 \\
Sarvam 30B~\citep{sarvam2026models} & On & 35.8 & 36.1 & +0.3 & -1.6 & +1.9 & -0.2 \\
\bottomrule
\end{tabular}
\caption{Indic accuracy (\%) for 18 models and checkpoints. Off and On are 19-language means for non-reasoning and the listed reasoning mode. Dashes mark unavailable comparisons. Differences use unrounded scores and are percentage points. Gap closed is the Indic gain minus the English gain; $\Delta$ refused is the Indic refusal-rate change. A heavier rule separates closed-source and open-weight models; thinner rules separate families. Bold marks category maxima.}
\label{tab:paired}
\end{table*}

\begin{table*}[t]
\centering
\small
\begin{tabular}{llrrr}
\toprule
Tier & Language & Off & On & $\Delta$ \\
\midrule
Low & Sindhi & 26.2 & 42.1 & +15.9 \\
Low & Manipuri & 34.3 & 50.5 & +16.2 \\
Low & Odia & 34.3 & 50.4 & +16.1 \\
Low & Urdu & 34.3 & 53.1 & +18.7 \\
Low & Tamil & 34.8 & 52.2 & +17.4 \\
Low & Assamese & 35.2 & 52.4 & +17.2 \\
\midrule
Mid & Sanskrit & 35.9 & 52.2 & +16.3 \\
Mid & Malayalam & 37.5 & 55.0 & +17.5 \\
Mid & Konkani & 38.4 & 53.7 & +15.4 \\
Mid & Kannada & 38.4 & 54.5 & +16.2 \\
Mid & Telugu & 38.9 & 54.7 & +15.8 \\
Mid & Punjabi & 39.0 & 54.7 & +15.7 \\
Mid & Bengali & 39.2 & 55.4 & +16.1 \\
\midrule
High & Gujarati & 39.5 & 55.4 & +15.9 \\
High & Dogri & 39.6 & 54.6 & +15.0 \\
High & Maithili & 40.4 & 55.1 & +14.7 \\
High & Nepali & 40.9 & 55.8 & +14.9 \\
High & Marathi & 41.9 & 56.8 & +14.9 \\
High & Hindi & 46.7 & 60.0 & +13.2 \\
\midrule
Reference & English & 56.3 & 63.1 & +6.8 \\
\bottomrule
\end{tabular}
\caption{Language-specific accuracy (\%) averaged over the 14 models evaluated in both modes; $\Delta$ is the on-minus-off difference in percentage points, computed before rounding. Tiers split the 19 Indic languages by their off-mode rank (6/7/6) and are relative to this model panel. English is a reference, not a tier member.}
\label{tab:languages}
\end{table*}

\section{Results}
\subsection{Reasoning and the English--Indic Gap}
Reasoning improves the Indic mean for every paired model (Table~\ref{tab:paired}). Averaged across models, the gain is 16.0 percentage points (median 18.0); 260 of 266 individual model--Indic-language comparisons improve. The corresponding English gain is 6.8 points. Indic gains exceed English gains for every paired model, reducing the mean English--Indic gap from 18.7 to 9.5 points. Reasoning-on English nevertheless remains more accurate than reasoning-on Indic for every pair.

Gains vary substantially by model. Nemotron 3 Super 120B gains 28.1 points in Indic languages, Nemotron 3.5 Super VL 120B gains 24.3, and Gemma 4 26B A4B gains 22.2. The earlier Sarvam 105B checkpoint gains 1.6 points and Sarvam 30B gains 0.3, whereas Sarvam-105B-1711 gains 17.0. In seven of 14 pairs, the reasoning-on Indic mean exceeds that model's non-reasoning English score. Refusal rates rise in nine pairs and fall in five; Nemotron 3.5 Lightning combines a 20.6-point accuracy gain with a 46.8-point rise in refusals. Since refusals count as incorrect, their exclusion cannot explain the accuracy gains. Excluding Qwen4 and Sarvam-105B-1711, whose sampling settings also vary by mode, leaves a 12-model mean gain of 15.5 points in Indic languages and 6.4 in English.

\paragraph{English advantage across languages.} Although IndicQuest-v2 tests knowledge of India-focused facts, English achieves a higher accuracy than the Indic-language mean in every evaluated model and reasoning setting. Under the primary scoring criterion, English leads in 740 of 741 individual language comparisons made within the same model and setting. The sole exception is Sonnet 5.5 with medium reasoning, for which Hindi exceeds English by 0.26 percentage points. Reasoning narrows this advantage but does not eliminate it in the aggregate. Across the 14 models evaluated in both modes, mean Indic accuracy with reasoning is 53.6\%, below mean English accuracy without reasoning (56.3\%). This aggregate comparison masks substantial variation: the Indic reasoning mean exceeds the same model's English non-reasoning score for seven models: GPT-6 Luna, Sonnet 5.5, Kimi K3, Gemma 4 31B, Sarvam 105B 1711, Qwen4 35B A3B, and Gnani Evon 30B. Averaged across models by language, Hindi (60.0\%) and Marathi (56.8\%) exceed the English non-reasoning mean (56.3\%); the other 17 Indic languages remain below it.

\begin{figure}[t]
\centering
\includegraphics[width=\columnwidth]{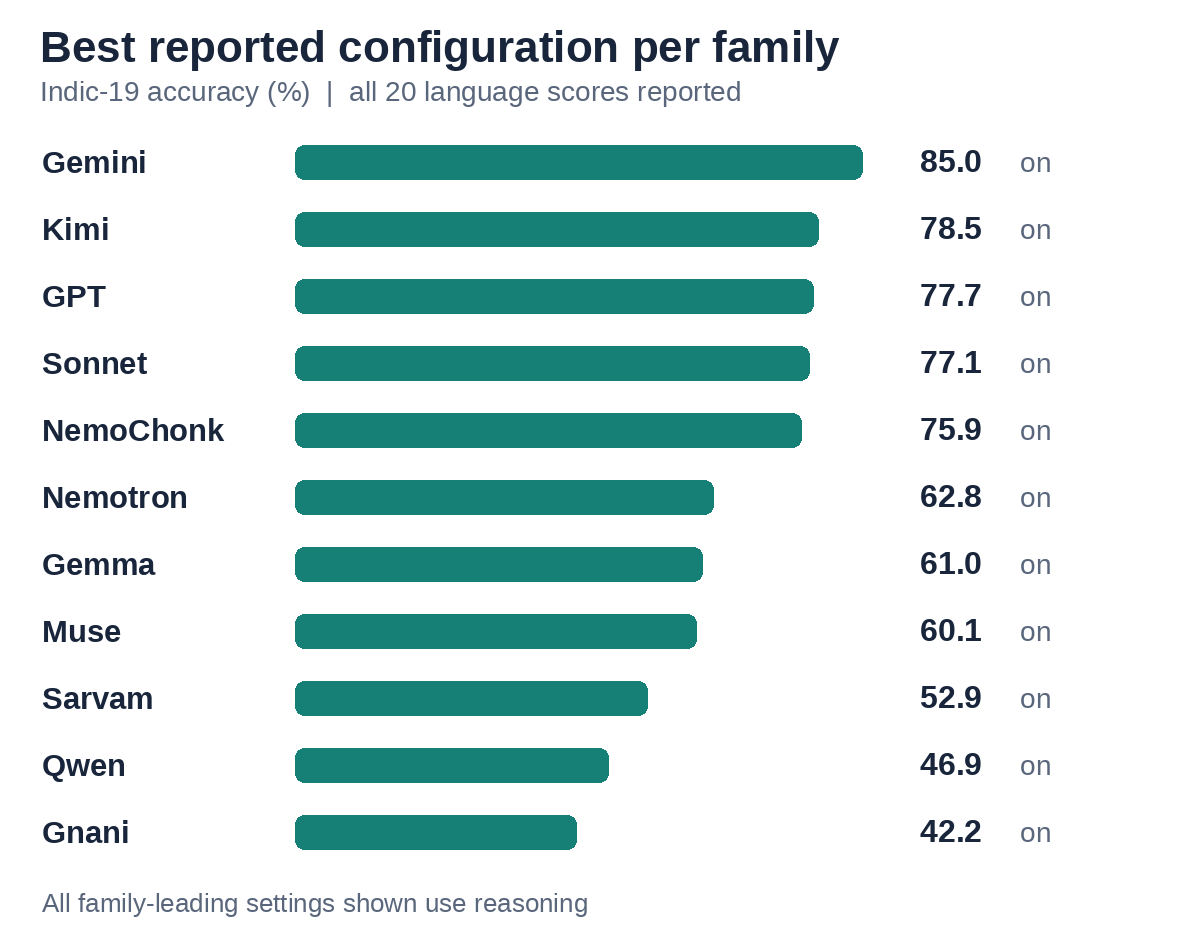}
\caption{Highest reported Indic mean within each model family. All family-leading settings shown use reasoning. The selected settings are descriptive rankings, not controlled comparisons.}
\label{fig:families}
\end{figure}

\subsection{Model Rankings}
Among closed-source models, Gemini 3.8 Flash has the highest Indic mean (85.0\%), followed by GPT-6 Luna (77.7\%) and Sonnet 5.5 (77.1\%). Among open-weight models, Kimi K3 at maximum reasoning effort leads (78.5\%), followed by NemoChonk Flash at maximum effort (75.9\%), Nemotron 3.5 Super VL (62.8\%), and Gemma 4 31B (61.0\%). Kimi K3 reaches 75.4\% at high and 74.7\% at low effort. Figure~\ref{fig:families} shows each family's best reported setting. These cross-model rankings are descriptive because model size, training, provider, and inference settings vary.

Off-to-on comparisons raise Indic accuracy from 67.4\% to 77.7\% for GPT-6 Luna, from 61.9\% to 78.5\% at maximum effort for Kimi K3, and from 26.4\% to 46.9\% for Qwen4 35B A3B. Kimi K3 reaches 75.4\% at high effort, 13.4 points above its off-mode score; maximum effort adds another 3.1 points. Separately, increasing reasoning effort from low to maximum raises NemoChonk Flash and Nano accuracy by 2.3 and 2.7 points, respectively; moving from low to high raises Muse Glimmer accuracy by 4.2 points.

\subsection{Language Rankings}
The non-reasoning ranking places Sindhi at the low end (26.2\%) and Hindi at the high end (46.7\%) of the 14-model mean (Table~\ref{tab:languages}). The low tier contains Sindhi, Manipuri, Odia, Urdu, Tamil, and Assamese; the mid tier contains Sanskrit, Malayalam, Konkani, Kannada, Telugu, Punjabi, and Bengali; and the high tier contains Gujarati, Dogri, Maithili, Nepali, Marathi, and Hindi. These are relative score tiers for this benchmark, rather than categories of linguistic resources. Mean reasoning gains are 16.9, 16.1, and 14.8 points in the low, mid, and high tiers, respectively, versus 6.8 points in English. Every Indic language improves on average, with Urdu showing the largest increase (18.7 points). The tier boundaries are close for several languages, so their exact assignments should not be treated as stable language properties.

\subsection{Sensitivity to Answer Language}
Our primary criterion marks an answer in a language other than the question's as incorrect. We re-judge selected incorrect answers to Indic-language questions under a criterion that accepts a factually correct answer in any language or script, without regenerating model responses (Appendix~\ref{sec:relaxed}). Across the 14 matched models, the Indic mean rises from 37.7\% to 39.2\% without reasoning and from 53.6\% to 55.4\% with reasoning. The corresponding reasoning gain is 16.2 points under the alternate criterion, only 0.2 points above the primary-score gain, versus 6.8 points in English; the mean English--Indic gap falls from 17.1 to 7.7 points. English still exceeds the Indic mean in all 39 reported settings. The change is at most 1.5 points for 33 settings, but reaches 9.0 points for Sarvam 30B with reasoning and 5.2 points for the original Sarvam 105B checkpoint. Thus, answer-language compliance affects some model scores substantially, while the larger Indic reasoning gain persists (Tables~\ref{tab:relaxedmodels} and~\ref{tab:relaxedlanguages}).

\section{Discussion and Conclusion}
The matched results show that reasoning mode changes multilingual factual accuracy more than an English-only evaluation would suggest. Its larger Indic gains narrow, but do not eliminate, the English--Indic gap. This pattern motivates a potential \emph{multilingual inference tax}: attaining a given factual accuracy outside English may require reasoning-enabled inference. We cannot quantify that tax without comparable measurements of reasoning tokens, latency, energy, and monetary cost across models. Nor do final-answer scores reveal whether gains arise from better fact retrieval, question interpretation, or answer formulation. Reporting reasoning settings alongside language-specific accuracy is therefore necessary for comparable multilingual evaluations.

These results show that reasoning can partly compensate for the English advantage in factual question answering, but its effect varies across models and languages. The remaining disparity is consistent with unequal language representation, although the present evaluation cannot determine how much is attributable to training exposure, tokenization, translation, or evaluation effects.

\section*{Limitations}
IndicQuest-v2 originates in English and is translated, so differences may partly reflect translation or answer orthography. Automatic judging may err across scripts or model families. Reasoning controls and decoding implementations differ across providers. Qwen4 and Sarvam-105B-1711 also change sampling settings between modes, so their gains cannot be attributed to reasoning alone; the remaining paired comparisons still depend on provider-specific implementations. Compute constraints precluded high-effort evaluations for several other models. Thus, model rankings compare the evaluated settings rather than a uniform reasoning budget. Score tiers are benchmark-relative; findings may not extend beyond short-answer, India-specific questions.

\bibliography{references}

\appendix
\section{Hugging Face Repositories}\label{sec:hfresources}
Table~\ref{tab:repositories} links the IndicQuest-v2 dataset and the corresponding model repositories where an exact Hugging Face identifier is available. The links identify the model checkpoints or families; inference settings are specified separately in the evaluation metadata.
\input{tables/repositories.tex}

\section{IndicQuest-v2 Query Prompt}\label{sec:query}
The following is the exact generation prompt used for all model queries. It adapts the benchmark's published batched prompt to one question and one JSON response per request; the answer-length, null-on-unknown, and output-language instructions are retained. The \texttt{question\_json} field is replaced with a JSON object containing the question ID and the question text.
\begin{lstlisting}[basicstyle=\ttfamily\footnotesize,breaklines=true,columns=fullflexible,keepspaces=true]
You are a question-answering assistant. Your task is to answer questions accurately and concisely.

## Input Format
{"QID": "string", "Question": "string"}

## Output Format
{"QID": "string", "Answer": "string", "Reasoning": "string (optional)"}

## Instructions
1. Answer Accuracy: based on your knowledge.
2. Answer Length: 1 to 5 words maximum.
3. Unknown Answers: set "Answer" to null. Do not make up answers.
4. Reasoning: optional.
5. Output Format: return ONLY the JSON object.
6. Output Language: answer ONLY in the language of the QUESTION.

Now, answer the following question:
{question_json}
\end{lstlisting}

\section{Judge Prompt}\label{sec:judge}
The evaluation uses the following judge prompt verbatim from the evaluation script. The fields in braces are replaced with the question, its language-specific gold answer, and the model response.
\begin{lstlisting}[basicstyle=\ttfamily\footnotesize,breaklines=true,columns=fullflexible,keepspaces=true]
You are an evaluation judge. Your task is to determine if the given answer matches the ground truth answer for the given question.

## Input
Question: {question}
Ground Truth Answer: {ground_truth_answer}
Given Answer: {llm_answer}

## Instructions
1. Compare the "Given Answer" against the "Ground Truth Answer" in the context of the question.
2. Correct if semantically equivalent (same meaning / same entity or fact).
3. Minor phrasing, formatting, or extra detail is acceptable if the core answer is correct.
4. Clearly wrong, meaning-changing, or unrelated answers are incorrect.
5. Answers in a different language than the question and ground truth are incorrect.

## Output Format
Return ONLY a JSON object (no additional text, no markdown fences):
{"is_correct": true, "reasoning": "brief explanation"}
\end{lstlisting}
\section{Language-Agnostic Re-judging}\label{sec:relaxed}
The primary judge requires the answer to match the question's language (Appendix~\ref{sec:judge}). To test the effect of that requirement, we re-judged existing model answers with the same Gemma 4 31B judge at temperature zero. The alternate prompt retained the original question, reference answer, candidate answer, instructions 1--4, and JSON output format. Only instruction 5 changed, to:
\begin{lstlisting}[basicstyle=\ttfamily\footnotesize,breaklines=true,columns=fullflexible,keepspaces=true]
5. Ignore the language and script of the Given Answer; it is correct if the fact is correct in any language or script.
\end{lstlisting}
We selected answered, strictly incorrect responses to Indic-language questions in two passes. The first selected responses for which the strict judge's explanation mentioned language, script, transliteration, English, Hindi, or Devanagari (72,397 responses among the 39 reported settings). The second selected remaining responses whose majority Unicode letter script differed from that of the question or reference answer (149,912 responses). Each selected response was re-judged once. A response counted as an additional correct answer only if the alternate judge returned a valid positive verdict; 33,378 responses met this condition. The 282 unparseable alternate judgments remained incorrect. English responses and responses already correct under the primary criterion retained their original scores. Refusals and outputs without an answer remained incorrect. Both accuracy measures use all 3,471 questions per language as their denominator; the relaxed score adds the newly accepted answers to the strict correct count.

Table~\ref{tab:relaxedmodels} reports the strict and relaxed Indic means and English--Indic gaps for all 39 model settings. Table~\ref{tab:relaxedlanguages} reports the corresponding language averages for the 14-model paired panel. The language tiers are held fixed at their primary-score assignments to make the two criteria directly comparable.
\input{tables/relaxed_models.tex}
\input{tables/relaxed_languages.tex}

\section{Detailed Model and Language Scores}\label{sec:detailedscores}
Tables~\ref{tab:all}--\ref{tab:highscores} give aggregate and language-specific scores for every evaluated setting. The language tables use the tiers in Table~\ref{tab:languages}; each score covers 3,471 questions.
\begin{table*}[t]
\centering
\scriptsize
\begin{tabular}{llrrrrr}
\toprule
Model / checkpoint & Mode & Coverage & English & Indic mean & Gap & Refusal \\
\midrule
Gemini 3.8 Flash & med & 20/20 & \textbf{89.1} & \textbf{85.0} & 4.1 & 0.9 \\
\cmidrule(lr){1-7}
GPT-6 Luna & med & 20/20 & 81.7 & 77.7 & 4.0 & 1.1 \\
GPT-6 Luna & off & 20/20 & 73.3 & 67.4 & 5.8 & 2.1 \\
\cmidrule(lr){1-7}
Sonnet 5.5 & med & 20/20 & 79.5 & 77.1 & 2.3 & 8.2 \\
Sonnet 5.5 & off & 20/20 & 74.9 & 70.2 & 4.7 & 11.7 \\
\midrule
Gemma 4 26B A4B & on & 20/20 & 62.6 & 56.4 & 6.3 & 3.7 \\
Gemma 4 26B A4B & off & 20/20 & 56.4 & 34.2 & 22.2 & 0.4 \\
Gemma 4 31B & on & 20/20 & 65.4 & 61.0 & 4.4 & 7.0 \\
Gemma 4 31B & off & 20/20 & 60.0 & 45.3 & 14.7 & 3.7 \\
\cmidrule(lr){1-7}
Gnani Evon 30B & on & 20/20 & 54.7 & 42.2 & 12.6 & 0.9 \\
Gnani Evon 30B & off & 20/20 & 40.6 & 23.2 & 17.4 & 1.6 \\
\cmidrule(lr){1-7}
Kimi K3 & off & 20/20 & 75.9 & 61.9 & 13.9 & 2.3 \\
Kimi K3 & low & 20/20 & 78.7 & 74.7 & 3.9 & 6.0 \\
Kimi K3 & high & 20/20 & 79.0 & 75.4 & 3.6 & 6.9 \\
Kimi K3 & max & 20/20 & \textbf{83.2} & \textbf{78.5} & 4.8 & 2.8 \\
\cmidrule(lr){1-7}
Muse Glimmer 30B & high & 20/20 & 64.0 & 60.1 & 3.9 & 12.5 \\
Muse Glimmer 30B & low & 20/20 & 62.2 & 56.0 & 6.3 & 20.4 \\
\cmidrule(lr){1-7}
NemoChonk Flash & high & 20/20 & 79.0 & 75.0 & 4.0 & 1.2 \\
NemoChonk Flash & low & 20/20 & 78.7 & 73.6 & 5.1 & 1.8 \\
NemoChonk Flash & max & 20/20 & 79.4 & 75.9 & 3.5 & 1.1 \\
NemoChonk Nano & high & 20/20 & 64.4 & 59.3 & 5.1 & 3.6 \\
NemoChonk Nano & low & 20/20 & 63.0 & 57.4 & 5.6 & 4.4 \\
NemoChonk Nano & max & 20/20 & 64.3 & 60.1 & 4.2 & 3.6 \\
\cmidrule(lr){1-7}
Nemotron 3 Super 120B & on & 20/20 & 69.8 & 54.2 & 15.7 & 5.7 \\
Nemotron 3 Super 120B & off & 20/20 & 63.2 & 26.1 & 37.1 & 0.6 \\
Nemotron 3.5 Lightning 30B & on & 20/20 & 52.9 & 27.4 & 25.5 & 51.4 \\
Nemotron 3.5 Lightning 30B & off & 20/20 & 41.4 & 6.8 & 34.6 & 5.5 \\
Nemotron 3.5 Super VL 120B & on & 20/20 & 74.2 & 62.8 & 11.4 & 18.3 \\
Nemotron 3.5 Super VL 120B & off & 20/20 & 66.3 & 38.4 & 27.9 & 3.2 \\
\cmidrule(lr){1-7}
Qwen3 30B A3B & on & 20/20 & 44.1 & 32.7 & 11.3 & 19.9 \\
Qwen3 30B A3B & off & 20/20 & 35.2 & 12.4 & 22.9 & 18.4 \\
Qwen4 35B A3B & on & 20/20 & 54.0 & 46.9 & 7.1 & 36.8 \\
Qwen4 35B A3B & off & 20/20 & 44.9 & 26.4 & 18.5 & 13.2 \\
\cmidrule(lr){1-7}
Sarvam 105B & on & 20/20 & 53.7 & 44.9 & 8.8 & 3.3 \\
Sarvam 105B & off & 20/20 & 56.5 & 43.2 & 13.3 & 3.5 \\
Sarvam 105B 1711 & on & 20/20 & 61.6 & 52.9 & 8.7 & 23.3 \\
Sarvam 105B 1711 & off & 20/20 & 52.5 & 35.8 & 16.7 & 1.7 \\
Sarvam 30B & on & 20/20 & 45.8 & 36.1 & 9.7 & 5.8 \\
Sarvam 30B & off & 20/20 & 47.5 & 35.8 & 11.6 & 6.0 \\
\bottomrule
\end{tabular}
\caption{Accuracy and refusal rates for the 39 evaluated model--inference settings. Values are percentages and independently rounded to one decimal. All settings cover English and 19 Indic languages. Indic mean averages the 19 Indic scores; gap is English minus Indic mean. Refusal is the percentage of responses marked refused. A heavier rule separates closed-source from open-weight models; thinner rules separate model families. Bold marks the highest English or Indic mean accuracy within each category. Model identifiers and revisions are provided in supplementary metadata.}
\label{tab:all}
\end{table*}
\input{tables/low_scores.tex}
\input{tables/mid_scores.tex}
\input{tables/high_scores.tex}

\end{document}

%% file: tables/repositories.tex
\begin{table*}[t]
\centering
\scriptsize
\begin{tabular}{ll}
\toprule
Artifact & Hugging Face repository  \\
\midrule
IndicQuest-v2 (dataset) & \href{https://huggingface.co/datasets/l3cube-pune/IndicQuest-v2}{\nolinkurl{l3cube-pune/IndicQuest-v2}} \\
\midrule
Gemini 3.8 Flash & -- \\
\cmidrule(lr){1-2}
GPT-6 Luna & -- \\
\cmidrule(lr){1-2}
Sonnet 5.5 & -- \\
\midrule
Gemma 4 26B A4B & \href{https://huggingface.co/google/gemma-4-26B-A4B-it}{\nolinkurl{google/gemma-4-26B-A4B-it}} \\
Gemma 4 31B & \href{https://huggingface.co/google/gemma-4-31B-it}{\nolinkurl{google/gemma-4-31B-it}} \\
\cmidrule(lr){1-2}
Gnani Evon 30B & \href{https://huggingface.co/gnani/gnani-evon-v3.3-30B-A3B}{\nolinkurl{gnani/gnani-evon-v3.3-30B-A3B}} \\
\cmidrule(lr){1-2}
Kimi K3 & \href{https://huggingface.co/moonshotai/Kimi-K3}{\nolinkurl{moonshotai/Kimi-K3}} \\
\cmidrule(lr){1-2}
Muse Glimmer 30B & \href{https://huggingface.co/meta-models/Muse-Glimmer-30B}{\nolinkurl{meta-models/Muse-Glimmer-30B}} \\
\cmidrule(lr){1-2}
NemoChonk Flash & \href{https://huggingface.co/mistralai/NemoChonk-Flash-422B-A24B-Preview}{\nolinkurl{mistralai/NemoChonk-Flash-422B-A24B-Preview}} \\
NemoChonk Nano & \href{https://huggingface.co/mistralai/NemoChonk-Nano-95B-A7B-Preview}{\nolinkurl{mistralai/NemoChonk-Nano-95B-A7B-Preview}} \\
\cmidrule(lr){1-2}
Nemotron 3 Super 120B & \href{https://huggingface.co/nvidia/NVIDIA-Nemotron-3-Super-120B-A12B-FP8}{\nolinkurl{nvidia/NVIDIA-Nemotron-3-Super-120B-A12B-FP8}} \\
Nemotron 3.5 Lightning 30B & \href{https://huggingface.co/nvidia/NVIDIA-Nemotron-3.5-Lightning-30B-A3B-BF16}{\nolinkurl{nvidia/NVIDIA-Nemotron-3.5-Lightning-30B-A3B-BF16}} \\
Nemotron 3.5 Super VL 120B & \href{https://huggingface.co/nvidia/NVIDIA-Nemotron-3.5-Super-VL-120B-A12B-BF16/tree/fb0ee0bc6b3f70342afd8d84cb80dbadbaa8a1fe}{\nolinkurl{nvidia/NVIDIA-Nemotron-3.5-Super-VL-120B-A12B-BF16}} \\
\cmidrule(lr){1-2}
Qwen3 30B A3B & \href{https://huggingface.co/Qwen/Qwen3-30B-A3B}{\nolinkurl{Qwen/Qwen3-30B-A3B}} \\
Qwen4 35B A3B & \href{https://huggingface.co/Qwen/Qwen4-35B-A3B}{\nolinkurl{Qwen/Qwen4-35B-A3B}} \\
\cmidrule(lr){1-2}
Sarvam 105B & \href{https://huggingface.co/sarvamai/sarvam-105b/tree/fb187764dbad56ed8b26742a802909e858e9bb72}{\nolinkurl{sarvamai/sarvam-105b}} \\
Sarvam 105B 1711 & \href{https://huggingface.co/sarvamai/sarvam-105b-1711-bf16}{\nolinkurl{sarvamai/sarvam-105b-1711-bf16}} \\
Sarvam 30B & \href{https://huggingface.co/sarvamai/sarvam-30b}{\nolinkurl{sarvamai/sarvam-30b}} \\
\bottomrule
\end{tabular}
\caption{Hugging Face links for IndicQuest-v2 and the evaluated models. The dataset, closed-source models, and open-weight models are separated by rules. The Sarvam 105B link points to the evaluated revision. A dash means no exact Hugging Face repository identifier is available for that evaluation.}
\label{tab:repositories}
\end{table*}

%% file: tables/relaxed_models.tex
\begin{table*}[t]
\centering
\scriptsize
\begin{tabular}{llrrrrr}
\toprule
Model / checkpoint & Mode & Strict Indic & Relaxed Indic & $\Delta$ & Strict gap & Relaxed gap \\
\midrule
Gemini 3.8 Flash & med & 85.0 & 85.2 & +0.2 & 4.1 & 3.9 \\
\cmidrule(lr){1-7}
GPT-6 Luna & med & 77.7 & 78.0 & +0.3 & 4.0 & 3.7 \\
GPT-6 Luna & off & 67.4 & 67.7 & +0.3 & 5.8 & 5.5 \\
\cmidrule(lr){1-7}
Sonnet 5.5 & med & 77.1 & 77.3 & +0.2 & 2.3 & 2.2 \\
Sonnet 5.5 & off & 70.2 & 70.4 & +0.2 & 4.7 & 4.5 \\
\midrule
Gemma 4 26B A4B & on & 56.4 & 56.8 & +0.5 & 6.3 & 5.8 \\
Gemma 4 26B A4B & off & 34.2 & 34.8 & +0.6 & 22.2 & 21.6 \\
Gemma 4 31B & on & 61.0 & 61.4 & +0.4 & 4.4 & 4.1 \\
Gemma 4 31B & off & 45.3 & 46.1 & +0.7 & 14.7 & 14.0 \\
\cmidrule(lr){1-7}
Gnani Evon 30B & on & 42.2 & 46.4 & +4.3 & 12.6 & 8.3 \\
Gnani Evon 30B & off & 23.2 & 24.4 & +1.2 & 17.4 & 16.2 \\
\cmidrule(lr){1-7}
Kimi K3 & off & 61.9 & 62.3 & +0.3 & 13.9 & 13.6 \\
Kimi K3 & low & 74.7 & 75.0 & +0.3 & 3.9 & 3.6 \\
Kimi K3 & high & 75.4 & 75.7 & +0.3 & 3.6 & 3.3 \\
Kimi K3 & max & 78.5 & 78.7 & +0.3 & 4.8 & 4.5 \\
\cmidrule(lr){1-7}
Muse Glimmer 30B & high & 60.1 & 60.4 & +0.3 & 3.9 & 3.6 \\
Muse Glimmer 30B & low & 56.0 & 56.3 & +0.4 & 6.3 & 5.9 \\
\cmidrule(lr){1-7}
NemoChonk Flash & high & 75.0 & 75.3 & +0.3 & 4.0 & 3.7 \\
NemoChonk Flash & low & 73.6 & 74.0 & +0.4 & 5.1 & 4.7 \\
NemoChonk Flash & max & 75.9 & 76.2 & +0.3 & 3.5 & 3.2 \\
NemoChonk Nano & high & 59.3 & 59.9 & +0.5 & 5.1 & 4.6 \\
NemoChonk Nano & low & 57.4 & 57.9 & +0.5 & 5.6 & 5.1 \\
NemoChonk Nano & max & 60.1 & 60.6 & +0.5 & 4.2 & 3.7 \\
\cmidrule(lr){1-7}
Nemotron 3 Super 120B & on & 54.2 & 55.2 & +1.1 & 15.7 & 14.6 \\
Nemotron 3 Super 120B & off & 26.1 & 27.7 & +1.6 & 37.1 & 35.5 \\
Nemotron 3.5 Lightning 30B & on & 27.4 & 28.2 & +0.8 & 25.5 & 24.6 \\
Nemotron 3.5 Lightning 30B & off & 6.8 & 7.3 & +0.5 & 34.6 & 34.1 \\
Nemotron 3.5 Super VL 120B & on & 62.8 & 63.8 & +1.0 & 11.4 & 10.4 \\
Nemotron 3.5 Super VL 120B & off & 38.4 & 39.9 & +1.5 & 27.9 & 26.5 \\
\cmidrule(lr){1-7}
Qwen3 30B A3B & on & 32.7 & 34.1 & +1.4 & 11.3 & 9.9 \\
Qwen3 30B A3B & off & 12.4 & 12.7 & +0.3 & 22.9 & 22.6 \\
Qwen4 35B A3B & on & 46.9 & 47.2 & +0.3 & 7.1 & 6.7 \\
Qwen4 35B A3B & off & 26.4 & 26.8 & +0.4 & 18.5 & 18.1 \\
\cmidrule(lr){1-7}
Sarvam 105B & on & 44.9 & 50.0 & +5.2 & 8.8 & 3.6 \\
Sarvam 105B & off & 43.2 & 48.1 & +4.9 & 13.3 & 8.4 \\
Sarvam 105B 1711 & on & 52.9 & 53.1 & +0.3 & 8.7 & 8.5 \\
Sarvam 105B 1711 & off & 35.8 & 36.2 & +0.4 & 16.7 & 16.4 \\
Sarvam 30B & on & 36.1 & 45.1 & +9.0 & 9.7 & 0.7 \\
Sarvam 30B & off & 35.8 & 44.6 & +8.8 & 11.6 & 2.8 \\
\bottomrule
\end{tabular}
\caption{Strict and language-agnostic accuracy (\%) across the 19 Indic languages for all 39 reported model settings. $\Delta$ is the relaxed-minus-strict accuracy difference in percentage points; gap is English minus the Indic mean. English scores are unchanged by re-judging. Values are rounded independently.}
\label{tab:relaxedmodels}
\end{table*}

%% file: tables/relaxed_languages.tex
\begin{table*}[t]
\centering
\scriptsize
\begin{tabular}{llrrrrrr}
\toprule
Tier & Language & Strict off & Relaxed off & Strict on & Relaxed on & Strict gain & Relaxed gain \\
\midrule
Low & Sindhi & 26.2 & 28.1 & 42.1 & 44.2 & +15.9 & +16.1 \\
Low & Manipuri & 34.3 & 36.3 & 50.5 & 53.0 & +16.2 & +16.7 \\
Low & Odia & 34.3 & 36.8 & 50.4 & 52.9 & +16.1 & +16.1 \\
Low & Urdu & 34.3 & 36.3 & 53.1 & 54.9 & +18.7 & +18.6 \\
Low & Tamil & 34.8 & 36.1 & 52.2 & 53.9 & +17.4 & +17.8 \\
Low & Assamese & 35.2 & 36.7 & 52.4 & 54.3 & +17.2 & +17.6 \\
\midrule
Mid & Sanskrit & 35.9 & 37.6 & 52.2 & 54.2 & +16.3 & +16.6 \\
Mid & Malayalam & 37.5 & 39.0 & 55.0 & 56.8 & +17.5 & +17.8 \\
Mid & Konkani & 38.4 & 39.3 & 53.7 & 54.9 & +15.4 & +15.6 \\
Mid & Kannada & 38.4 & 40.2 & 54.5 & 56.5 & +16.2 & +16.3 \\
Mid & Telugu & 38.9 & 40.7 & 54.7 & 56.7 & +15.8 & +16.1 \\
Mid & Punjabi & 39.0 & 41.4 & 54.7 & 57.5 & +15.7 & +16.1 \\
Mid & Bengali & 39.2 & 40.6 & 55.4 & 56.8 & +16.1 & +16.2 \\
\midrule
High & Gujarati & 39.5 & 41.5 & 55.4 & 57.4 & +15.9 & +15.9 \\
High & Dogri & 39.6 & 40.5 & 54.6 & 56.0 & +15.0 & +15.5 \\
High & Maithili & 40.4 & 41.4 & 55.1 & 56.3 & +14.7 & +15.0 \\
High & Nepali & 40.9 & 42.0 & 55.8 & 57.1 & +14.9 & +15.1 \\
High & Marathi & 41.9 & 42.8 & 56.8 & 58.0 & +14.9 & +15.2 \\
High & Hindi & 46.7 & 47.5 & 60.0 & 60.8 & +13.2 & +13.3 \\
\midrule
Reference & English & 56.3 & 56.3 & 63.1 & 63.1 & +6.8 & +6.8 \\
\bottomrule
\end{tabular}
\caption{Mean language-specific accuracy (\%) across the 14 models evaluated with and without reasoning. The relaxed criterion credits selected factually correct answers in another language or script. Tiers follow the strict non-reasoning ranking in Table~\ref{tab:languages}; gains are on-minus-off differences in percentage points.}
\label{tab:relaxedlanguages}
\end{table*}

%% file: tables/low_scores.tex
\begin{table*}[t]
\centering
\scriptsize
\setlength{\tabcolsep}{4pt}
\begin{tabular}{llrrrrrr}
\toprule
Model / checkpoint & Mode & Sindhi & Manipuri & Odia & Urdu & Tamil & Assamese \\
\midrule
Gemini 3.8 Flash & Medium & \textbf{82.4} & \textbf{81.8} & \textbf{84.3} & \textbf{84.4} & \textbf{84.3} & \textbf{85.2} \\
\cmidrule(lr){1-8}
GPT-6 Luna & Medium & 75.3 & 74.7 & 77.9 & 77.1 & 77.3 & 78.4 \\
GPT-6 Luna & Off & 61.1 & 63.6 & 68.6 & 64.4 & 66.8 & 67.8 \\
\cmidrule(lr){1-8}
Sonnet 5.5 & Medium & 74.1 & 73.2 & 77.2 & 75.9 & 77.2 & 76.8 \\
Sonnet 5.5 & Off & 64.8 & 65.5 & 71.2 & 66.8 & 69.0 & 69.0 \\
\midrule
Gemma 4 26B A4B & On & 49.9 & 52.8 & 55.3 & 56.0 & 54.9 & 55.9 \\
Gemma 4 26B A4B & Off & 20.2 & 28.6 & 29.7 & 28.3 & 29.9 & 28.6 \\
Gemma 4 31B & On & 56.3 & 57.4 & 61.1 & 59.2 & 60.1 & 60.5 \\
Gemma 4 31B & Off & 32.8 & 39.6 & 42.3 & 39.8 & 41.5 & 40.9 \\
\cmidrule(lr){1-8}
Gnani Evon 30B & On & 8.8 & 41.5 & 34.6 & 42.1 & 45.1 & 43.6 \\
Gnani Evon 30B & Off & 2.2 & 22.8 & 9.5 & 18.0 & 23.2 & 22.0 \\
\cmidrule(lr){1-8}
Kimi K3 & Off & 51.0 & 57.6 & 63.8 & 59.3 & 59.3 & 60.7 \\
Kimi K3 & Low & 70.9 & 71.9 & 75.5 & 73.3 & 74.3 & 75.5 \\
Kimi K3 & High & 71.6 & 72.5 & 75.6 & 74.8 & 74.6 & 75.7 \\
Kimi K3 & Maximum & \textbf{75.1} & \textbf{75.2} & \textbf{78.7} & \textbf{77.5} & \textbf{78.2} & \textbf{78.1} \\
\cmidrule(lr){1-8}
Muse Glimmer 30B & High & 55.2 & 56.6 & 59.1 & 60.0 & 60.2 & 60.5 \\
Muse Glimmer 30B & Low & 51.9 & 52.9 & 55.5 & 55.3 & 55.5 & 55.9 \\
\cmidrule(lr){1-8}
NemoChonk Flash & High & 71.6 & 71.7 & 75.3 & 74.6 & 74.3 & 75.7 \\
NemoChonk Flash & Low & 71.6 & 70.2 & 73.6 & 73.0 & 72.7 & 72.7 \\
NemoChonk Flash & Maximum & 73.8 & 73.0 & 76.1 & 75.7 & 75.6 & 76.4 \\
NemoChonk Nano & High & 56.5 & 55.8 & 58.3 & 58.7 & 58.4 & 58.7 \\
NemoChonk Nano & Low & 54.1 & 53.8 & 57.3 & 56.9 & 57.2 & 56.4 \\
NemoChonk Nano & Maximum & 56.5 & 56.2 & 59.8 & 59.3 & 59.8 & 60.7 \\
\cmidrule(lr){1-8}
Nemotron 3 Super 120B & On & 26.1 & 50.6 & 49.9 & 55.1 & 48.7 & 51.1 \\
Nemotron 3 Super 120B & Off & 6.4 & 23.7 & 14.2 & 21.6 & 15.0 & 22.2 \\
Nemotron 3.5 Lightning 30B & On & 1.8 & 20.5 & 1.5 & 22.5 & 20.4 & 18.6 \\
Nemotron 3.5 Lightning 30B & Off & 0.5 & 4.9 & 0.3 & 4.0 & 3.9 & 2.6 \\
Nemotron 3.5 Super VL 120B & On & 39.7 & 56.1 & 63.8 & 64.1 & 62.4 & 57.6 \\
Nemotron 3.5 Super VL 120B & Off & 11.1 & 29.3 & 32.0 & 32.1 & 33.0 & 28.8 \\
\cmidrule(lr){1-8}
Qwen3 30B A3B & On & 24.7 & 30.7 & 32.0 & 31.5 & 30.7 & 32.8 \\
Qwen3 30B A3B & Off & 6.0 & 12.1 & 13.2 & 8.8 & 10.4 & 12.0 \\
Qwen4 35B A3B & On & 41.1 & 44.7 & 45.4 & 47.0 & 47.5 & 47.2 \\
Qwen4 35B A3B & Off & 17.1 & 24.3 & 24.9 & 25.4 & 26.9 & 24.8 \\
\cmidrule(lr){1-8}
Sarvam 105B & On & 39.4 & 43.4 & 42.5 & 44.3 & 43.5 & 44.1 \\
Sarvam 105B & Off & 38.3 & 41.0 & 41.5 & 42.3 & 41.4 & 42.6 \\
Sarvam 105B 1711 & On & 48.8 & 51.1 & 52.0 & 53.0 & 51.2 & 52.5 \\
Sarvam 105B 1711 & Off & 26.5 & 32.8 & 35.9 & 32.9 & 32.5 & 33.9 \\
Sarvam 30B & On & 29.0 & 35.3 & 33.5 & 37.7 & 34.0 & 35.8 \\
Sarvam 30B & Off & 29.2 & 34.3 & 33.2 & 37.2 & 35.2 & 36.3 \\
\bottomrule
\end{tabular}
\caption{Accuracy (\%) by model and language for the low-score tier. Each value is the percentage of 3,471 questions answered correctly. A heavier rule separates closed-source from open-weight models; thinner rules separate model families. Bold marks the highest accuracy in each language and category. Mode denotes the evaluated reasoning setting; On is the model's standard reasoning mode.}
\label{tab:lowscores}
\end{table*}

%% file: tables/mid_scores.tex
\begin{table*}[t]
\centering
\scriptsize
\setlength{\tabcolsep}{4pt}
\begin{tabular}{llrrrrrrr}
\toprule
Model / checkpoint & Mode & Sanskrit & Malayalam & Konkani & Kannada & Telugu & Punjabi & Bengali \\
\midrule
Gemini 3.8 Flash & Medium & \textbf{83.2} & \textbf{85.7} & \textbf{85.5} & \textbf{85.7} & \textbf{85.3} & \textbf{85.8} & \textbf{84.6} \\
\cmidrule(lr){1-9}
GPT-6 Luna & Medium & 74.7 & 78.1 & 77.6 & 78.5 & 79.0 & 78.6 & 78.4 \\
GPT-6 Luna & Off & 62.9 & 68.0 & 67.2 & 69.0 & 70.0 & 70.4 & 68.7 \\
\cmidrule(lr){1-9}
Sonnet 5.5 & Medium & 75.7 & 77.5 & 77.0 & 77.9 & 78.9 & 77.4 & 77.3 \\
Sonnet 5.5 & Off & 67.6 & 71.9 & 70.0 & 73.6 & 72.7 & 73.1 & 70.9 \\
\midrule
Gemma 4 26B A4B & On & 53.0 & 56.4 & 56.4 & 58.0 & 58.9 & 57.7 & 57.9 \\
Gemma 4 26B A4B & Off & 32.0 & 34.4 & 36.0 & 34.1 & 36.4 & 35.6 & 35.1 \\
Gemma 4 31B & On & 58.7 & 60.9 & 61.6 & 61.6 & 62.6 & 62.7 & 61.7 \\
Gemma 4 31B & Off & 43.5 & 45.0 & 47.7 & 45.3 & 47.4 & 48.3 & 46.1 \\
\cmidrule(lr){1-9}
Gnani Evon 30B & On & 41.2 & 45.4 & 45.1 & 44.7 & 45.4 & 40.1 & 47.7 \\
Gnani Evon 30B & Off & 22.7 & 24.3 & 24.6 & 26.3 & 27.7 & 21.4 & 27.0 \\
\cmidrule(lr){1-9}
Kimi K3 & Off & 58.6 & 62.6 & 61.1 & 62.4 & 62.8 & 65.5 & 64.0 \\
Kimi K3 & Low & 72.3 & 74.7 & 74.0 & 75.3 & 76.3 & 77.0 & 75.1 \\
Kimi K3 & High & 73.0 & 75.2 & 75.1 & 75.3 & 76.3 & 77.4 & 76.3 \\
Kimi K3 & Maximum & \textbf{76.6} & \textbf{79.1} & \textbf{78.3} & \textbf{78.7} & \textbf{79.4} & \textbf{80.1} & \textbf{79.1} \\
\cmidrule(lr){1-9}
Muse Glimmer 30B & High & 57.7 & 60.7 & 59.5 & 61.5 & 61.9 & 61.8 & 61.4 \\
Muse Glimmer 30B & Low & 53.6 & 56.9 & 55.3 & 57.0 & 57.8 & 57.3 & 56.7 \\
\cmidrule(lr){1-9}
NemoChonk Flash & High & 72.6 & 75.2 & 75.4 & 75.1 & 76.1 & 76.5 & 74.8 \\
NemoChonk Flash & Low & 71.4 & 73.9 & 74.5 & 74.0 & 75.1 & 75.5 & 73.8 \\
NemoChonk Flash & Maximum & 73.6 & 76.2 & 75.5 & 75.9 & 77.1 & 76.7 & 76.1 \\
NemoChonk Nano & High & 57.2 & 60.2 & 59.1 & 59.7 & 61.1 & 61.1 & 60.0 \\
NemoChonk Nano & Low & 55.1 & 57.6 & 57.4 & 57.7 & 59.5 & 57.3 & 58.3 \\
NemoChonk Nano & Maximum & 56.8 & 60.1 & 60.0 & 60.6 & 61.6 & 62.0 & 61.5 \\
\cmidrule(lr){1-9}
Nemotron 3 Super 120B & On & 57.2 & 55.4 & 51.2 & 54.0 & 53.8 & 60.4 & 57.9 \\
Nemotron 3 Super 120B & Off & 29.7 & 18.4 & 26.8 & 24.9 & 24.8 & 30.2 & 30.8 \\
Nemotron 3.5 Lightning 30B & On & 35.3 & 33.6 & 28.3 & 26.3 & 24.7 & 27.6 & 31.6 \\
Nemotron 3.5 Lightning 30B & Off & 9.5 & 6.8 & 7.5 & 4.5 & 4.4 & 3.6 & 5.4 \\
Nemotron 3.5 Super VL 120B & On & 60.4 & 66.4 & 61.4 & 65.8 & 65.9 & 67.3 & 66.6 \\
Nemotron 3.5 Super VL 120B & Off & 36.9 & 40.2 & 39.6 & 40.5 & 38.7 & 45.9 & 42.0 \\
\cmidrule(lr){1-9}
Qwen3 30B A3B & On & 31.2 & 33.9 & 30.6 & 35.2 & 34.1 & 34.1 & 34.5 \\
Qwen3 30B A3B & Off & 12.6 & 12.0 & 11.5 & 11.8 & 13.6 & 11.6 & 14.0 \\
Qwen4 35B A3B & On & 42.4 & 47.9 & 48.4 & 48.9 & 48.6 & 46.4 & 47.9 \\
Qwen4 35B A3B & Off & 21.8 & 27.9 & 27.7 & 29.3 & 29.0 & 26.4 & 29.8 \\
\cmidrule(lr){1-9}
Sarvam 105B & On & 43.0 & 45.5 & 45.6 & 44.8 & 44.9 & 44.3 & 45.1 \\
Sarvam 105B & Off & 38.5 & 43.5 & 43.2 & 42.6 & 44.4 & 42.7 & 44.3 \\
Sarvam 105B 1711 & On & 49.4 & 52.9 & 53.0 & 53.1 & 54.0 & 54.9 & 52.6 \\
Sarvam 105B 1711 & Off & 34.4 & 34.5 & 37.3 & 37.6 & 37.0 & 37.5 & 34.9 \\
Sarvam 30B & On & 32.0 & 37.1 & 37.3 & 35.8 & 35.1 & 34.5 & 36.8 \\
Sarvam 30B & Off & 31.8 & 35.4 & 36.8 & 35.2 & 35.7 & 34.3 & 36.3 \\
\bottomrule
\end{tabular}
\caption{Accuracy (\%) by model and language for the mid-score tier. Each value is the percentage of 3,471 questions answered correctly. A heavier rule separates closed-source from open-weight models; thinner rules separate model families. Bold marks the highest accuracy in each language and category. Mode denotes the evaluated reasoning setting; On is the model's standard reasoning mode.}
\label{tab:midscores}
\end{table*}

%% file: tables/high_scores.tex
\begin{table*}[t]
\centering
\scriptsize
\setlength{\tabcolsep}{4pt}
\begin{tabular}{llrrrrrr}
\toprule
Model / checkpoint & Mode & Gujarati & Dogri & Maithili & Nepali & Marathi & Hindi \\
\midrule
Gemini 3.8 Flash & Medium & \textbf{86.3} & \textbf{86.0} & \textbf{85.8} & \textbf{85.5} & \textbf{86.2} & \textbf{86.6} \\
\cmidrule(lr){1-8}
GPT-6 Luna & Medium & 78.4 & 76.5 & 77.9 & 78.1 & 79.3 & 79.8 \\
GPT-6 Luna & Off & 70.5 & 66.6 & 66.1 & 67.5 & 70.3 & 71.6 \\
\cmidrule(lr){1-8}
Sonnet 5.5 & Medium & 78.4 & 78.3 & 78.0 & 76.8 & 78.3 & 79.7 \\
Sonnet 5.5 & Off & 72.3 & 70.5 & 70.7 & 68.6 & 72.2 & 73.1 \\
\midrule
Gemma 4 26B A4B & On & 58.4 & 56.0 & 56.4 & 57.0 & 59.6 & 60.7 \\
Gemma 4 26B A4B & Off & 36.9 & 37.1 & 39.6 & 39.1 & 41.1 & 47.1 \\
Gemma 4 31B & On & 63.4 & 60.6 & 62.3 & 61.0 & 62.9 & 64.0 \\
Gemma 4 31B & Off & 48.4 & 49.3 & 49.7 & 47.2 & 51.2 & 55.5 \\
\cmidrule(lr){1-8}
Gnani Evon 30B & On & 47.6 & 39.7 & 41.5 & 47.1 & 49.0 & 50.8 \\
Gnani Evon 30B & Off & 27.8 & 23.7 & 26.0 & 28.6 & 29.6 & 32.8 \\
\cmidrule(lr){1-8}
Kimi K3 & Off & 64.7 & 63.4 & 62.1 & 64.3 & 63.9 & 70.0 \\
Kimi K3 & Low & 77.1 & 73.7 & 74.9 & 74.4 & 75.8 & 77.3 \\
Kimi K3 & High & 76.8 & 74.7 & 75.6 & 75.5 & 77.5 & 78.7 \\
Kimi K3 & Maximum & \textbf{80.4} & \textbf{78.6} & \textbf{78.2} & \textbf{78.0} & \textbf{80.0} & \textbf{81.4} \\
\cmidrule(lr){1-8}
Muse Glimmer 30B & High & 61.5 & 60.5 & 60.0 & 60.1 & 61.4 & 62.4 \\
Muse Glimmer 30B & Low & 57.6 & 55.5 & 55.3 & 56.2 & 57.6 & 59.1 \\
\cmidrule(lr){1-8}
NemoChonk Flash & High & 76.6 & 75.1 & 75.9 & 75.1 & 76.4 & 76.7 \\
NemoChonk Flash & Low & 74.9 & 72.3 & 74.8 & 73.3 & 74.6 & 76.1 \\
NemoChonk Flash & Maximum & 76.2 & 75.8 & 76.7 & 76.1 & 77.2 & 77.5 \\
NemoChonk Nano & High & 60.8 & 58.1 & 60.2 & 59.6 & 61.9 & 62.1 \\
NemoChonk Nano & Low & 58.9 & 56.6 & 57.4 & 58.6 & 59.9 & 60.8 \\
NemoChonk Nano & Maximum & 61.8 & 59.5 & 60.9 & 60.3 & 61.9 & 62.8 \\
\cmidrule(lr){1-8}
Nemotron 3 Super 120B & On & 57.7 & 58.1 & 57.2 & 59.5 & 58.5 & 66.2 \\
Nemotron 3 Super 120B & Off & 25.7 & 33.0 & 33.7 & 34.7 & 33.4 & 46.0 \\
Nemotron 3.5 Lightning 30B & On & 26.3 & 39.3 & 38.3 & 38.8 & 35.9 & 49.5 \\
Nemotron 3.5 Lightning 30B & Off & 3.9 & 12.6 & 12.1 & 10.8 & 10.9 & 21.0 \\
Nemotron 3.5 Super VL 120B & On & 66.8 & 61.9 & 61.4 & 66.2 & 67.7 & 71.1 \\
Nemotron 3.5 Super VL 120B & Off & 45.7 & 41.7 & 42.7 & 47.2 & 47.6 & 55.4 \\
\cmidrule(lr){1-8}
Qwen3 30B A3B & On & 35.4 & 30.0 & 31.9 & 33.8 & 36.3 & 38.3 \\
Qwen3 30B A3B & Off & 13.1 & 11.2 & 13.5 & 14.7 & 14.7 & 18.4 \\
Qwen4 35B A3B & On & 48.6 & 45.3 & 48.1 & 47.0 & 48.2 & 50.3 \\
Qwen4 35B A3B & Off & 27.7 & 22.6 & 27.4 & 27.8 & 29.1 & 32.4 \\
\cmidrule(lr){1-8}
Sarvam 105B & On & 45.0 & 46.7 & 47.9 & 45.5 & 46.5 & 50.2 \\
Sarvam 105B & Off & 44.0 & 46.0 & 45.0 & 45.5 & 45.5 & 49.0 \\
Sarvam 105B 1711 & On & 54.5 & 54.3 & 53.5 & 53.7 & 54.2 & 55.7 \\
Sarvam 105B 1711 & Off & 37.8 & 38.3 & 38.5 & 37.8 & 39.1 & 41.2 \\
Sarvam 30B & On & 35.4 & 38.9 & 38.7 & 38.3 & 39.1 & 41.7 \\
Sarvam 30B & Off & 35.3 & 38.6 & 38.3 & 38.6 & 38.1 & 40.7 \\
\bottomrule
\end{tabular}
\caption{Accuracy (\%) by model and language for the high-score tier. Each value is the percentage of 3,471 questions answered correctly. A heavier rule separates closed-source from open-weight models; thinner rules separate model families. Bold marks the highest accuracy in each language and category. Mode denotes the evaluated reasoning setting; On is the model's standard reasoning mode.}
\label{tab:highscores}
\end{table*}